\documentclass{article}
\usepackage{spconf,amsmath,amssymb,amsfonts,graphicx,verbatim}
\usepackage[T1]{fontenc}
\usepackage{array,textcomp,stfloats,cite,xcolor,float,url,booktabs,nicefrac,microtype,multirow}
\usepackage[normalem]{ulem}
\usepackage{subfig}
\usepackage{hyperref}
\usepackage{tabularray}
\usepackage{enumitem}
\usepackage{placeins}
\setlist{nosep,leftmargin=14pt}
\usepackage{float}

\title{SEEING THROUGH THE INSTRUMENT: ONLINE RECONSTRUCTION OF OCCLUDED 3D SURGICAL SCENES VIA TRACKING-GUIDED MULTIMODAL INPAINTING}
\name{Wenzhi Yao$^{1,\#}$, Ziteng Liu$^{2,\#}$, Chenghong Zhang$^{1}$, Dongdong He$^{1}$, Zhichen Liu$^{1}$, Wenpeng Gao$^{1,2,*}$\thanks{\#These authors contributed equally. \\ * Corresponding author: Wenpeng Gao (wpgao@hit.edu.cn).}, Yili Fu$^{2}$}
\address{$^{1}$School of Life Science and Technology, Harbin Institute of Technology, Harbin, China\\
$^{2}$State Key Laboratory of Robotics and System, Harbin Institute of Technology, Harbin, China}

\begin{document}
\maketitle
\begin{abstract}
Surgical instruments frequently obstruct the endoscopic field of view, impairing visualization and increasing procedural risk. Joint image and depth inpainting can support the reconstruction of occluded scenes, but existing methods often require substantial computation, large datasets, or per-scene retraining. We present a tracking-guided online framework for 3D surgical scene reconstruction that combines a multi-task network for depth estimation and instrument segmentation with parallel inpainting pathways. A segmentation-prior embedded motion tracking (SPMA) module accelerates tissue deformation tracking, improving processing speed by $14.7\%$ over the baseline. Inter-frame motion information is exploited through a piecewise affine deformation model and Poisson fusion, without bidirectional optical flow estimation. Experiments on synthetic and real endoscopic datasets show that the framework runs at 15.58 frames per second and achieves competitive image and depth inpainting performance. The method enables occlusion-free 3D scene reconstruction without per-scene retraining, supporting online surgical visualization.

\end{abstract}


\section{Introduction}
In minimally invasive surgery (MIS), surgical instruments frequently obstruct the endoscopic field of view, reducing visualization quality and potentially increasing procedural risk~\cite{XIE2023Surgical}. Joint image and depth inpainting can restore visual appearance and 3D structure, supporting surgical scene understanding~\cite{Yang2024Efficient}.

Image inpainting methods include generative approaches, such as LaMa~\cite{Suvorov2021ResolutionrobustLM}, and flow-guided propagation methods~\cite{Li2022E2FGVI}. Although generative methods can produce plausible content, their computational demands may limit online deployment. Flow-based methods preserve temporal consistency but can struggle with large occlusions and require computationally expensive motion estimation~\cite{zhang2024exploiting}.

Depth inpainting has progressed from RGB-guided completion to neural scene representations, including NeRF- and 3D Gaussian splatting-based approaches~\cite{Yang2024Progressive,Wang2022Neural,Yang2024Efficient,liu2025endogaussian,Zhu2024EndoGS}. However, per-scene optimization and computational overhead remain challenges for online surgical applications~\cite{huang2025advancing}.

To address these limitations, we propose a tracking-guided framework for online joint image and depth inpainting. The framework integrates geometric rectification, multi-task depth estimation and instrument segmentation, and segmentation-prior embedded motion tracking. Piecewise affine deformation and Poisson fusion exploit spatiotemporal consistency without bidirectional optical flow estimation or per-scene retraining, enabling efficient reconstruction of occluded surgical scenes.

\section{Materials and Methods}

\begin{figure*}[htbp]
	\centering
	\includegraphics[width=0.88\linewidth]{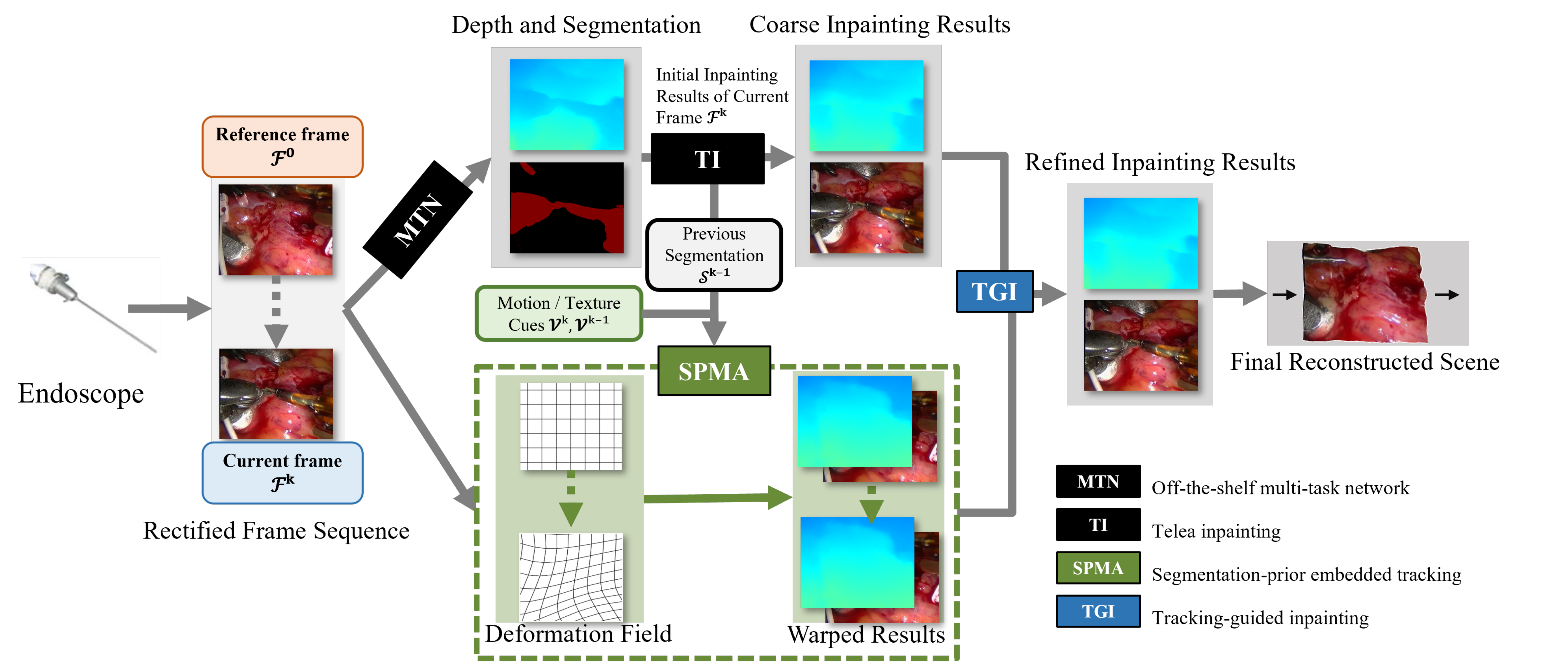}
	\caption{The proposed framework for online 3D reconstruction of occluded surgical scenes using tracking-guided multimodal inpainting.} 
	\label{fig:overall}
\end{figure*}
As illustrated in Fig.~\ref{fig:overall}, our framework adopts a dual-branch architecture for occlusion-free 3D surgical scene reconstruction. The first branch leverages a multi-task network (MTN) to jointly estimate depth and segment surgical instruments, followed by a Telea-based inpainting module (TI) that utilizes the coarse depth and segmentation results to recover scene appearance and depth in occluded regions from the current frame. In parallel, the second branch employs a segmentation-prior embedded tracking module (SPMA) to estimate tissue motion and generate deformation fields, which are then applied by a piecewise affine deformation model (PADM) to warp information from a reference frame to the current viewpoint, thereby recovering the occluded content through surface deformation tracking. Finally, the tracking-guided inpainting (TGI) module fuses the initial inpainting results from the first branch with the warped results from the second branch, combining inpainted depth and image information to refine the reconstruction and produce an occlusion-free 3D surgical scene with improved spatiotemporal consistency.

\subsection{Piecewise Affine Deformation Model}

For each video sequence, the frame with the least instrument occlusion
is selected as the fixed reference frame $\mathcal{F}^0$,
which defines the initial coordinate system for the
piecewise affine deformation model (PADM), including its mesh and control points. PADM discretizes the tissue surface into triangular elements and models deformation through triangle-wise affine transformations. It comprises a triangular mesh with $N_v$ vertices $\mathbf{s}\in\mathbb{R}^{2N_v}$, $N_c$ control points parameterized by barycentric coordinates, and a piecewise affine mapping for establishing inter-frame correspondences.

For any point $\mathbf{x}^0$ within triangle $T_i^0$ in the reference frame, its corresponding position in frame $\mathcal{F}^k$ is determined by the triangle-wise affine mapping:
\begin{equation}
\mathbf{x}^k=\mathbf{A}_i^k\mathbf{x}^0+\mathbf{b}_i^k,
\qquad \mathbf{x}^0\in T_i^0,
\label{eq:padm_mapping}
\end{equation}
where $\mathbf{A}_i^k\in\mathbb{R}^{2\times2}$ and $\mathbf{b}_i^k\in\mathbb{R}^{2}$ denote the affine transformation matrix and translation vector, respectively. The transformations defined over individual triangles collectively describe tissue deformation between frames~\cite{zhu2008fast}.

SPMA estimates motion and optimizes the deformation parameters used by PADM. The resulting mapping in Eq.~\eqref{eq:padm_mapping} warps reference-frame information to the current frame for subsequent inpainting.

\subsection{Segmentation-Prior Embedded Tracking}


SPMA adapts pMRF-ADS~\cite{LIU2023102775} by initializing tracking with the instrument segmentation mask and directly optimizing motion fields. A diagonal confidence matrix \(M^k\) identifies reliable and occluded control points. MAP estimation incorporates motion and texture cues while constraining control points within the instrument mask to be labeled as occluded:

\begin{equation} \label{eq:map01}
\begin{aligned}
\hat{M}^k &= \mathop{\arg\max}_{M^k} P\left(M^k \middle| \mathcal{V}^k, \mathcal{V}^{k-1}, \mathcal{S}^{k-1}\right) \\
&= \mathop{\arg\max}_{M^k} P\left(\mathcal{V}^k, \mathcal{V}^{k-1} \mid M^k, \mathcal{S}^{k-1}\right) P\left(M^k \mid \mathcal{S}^{k-1}\right)
\end{aligned}
\end{equation}

where $\mathcal{S}^{k-1}$ denotes the instrument region identified in frame $k-1$, and $M_{ii}^k=0$ for control points within this region. The likelihood term models the observed motion-field consistency, while the prior enforces the segmentation-based occlusion constraint.

According to the Hammersley–Clifford theorem,  the probability distribution of {the} mask value follows a Gibbs distribution. Then,  Eq. (\ref{eq:map01}) is converted into:

\begin{equation}
\begin{aligned}
\hat{M}^k
&= \mathop{\arg\min}_{M^k}
\left[
U_l\left(\mathcal{V}^k,\mathcal{V}^{k-1}
\mid M^k,\mathcal{S}^{k-1}\right)
+ U_p\left(M^k\mid\mathcal{S}^{k-1}\right)
\right] \\
&= \mathop{\arg\min}_{M^k}
\Bigg[
\sum_{(p_i,p_j)\in C_2}
\rho\left(\mathcal{V}^k(p_i),\mathcal{V}^k(p_j)\right)
\delta_{M_{i,i}^k,M_{j,j}^k}
\\
&\qquad
+ \sum_{(p_i,p_j)\in C_2}
\rho\left(\Delta\mathcal{V}^k(p_i),
\Delta\mathcal{V}^k(p_j)\right)
\delta_{M_{i,i}^k,M_{j,j}^k}
\\
&\qquad
+ \lambda \sum_{i\notin\mathcal{S}^{k-1}}
(1-M_{i,i}^k)
\Bigg].
\end{aligned}
\label{eq:mrf_energy_minimization}
\end{equation}

where $U_l(\cdot)$ and $U_p(\cdot)$ represent the likelihood and prior energy terms, respectively, $C_2$ is the set of pairwise cliques, $\rho(\cdot,\cdot)$ is a similarity function, $\delta$ is the Kronecker delta function, $\lambda$ is a weighting parameter, $\Delta\mathcal{V}^k(p_i) = \mathcal{V}^k(p_i) - \mathcal{V}^{k-1}(p_i)$ represents the temporal difference of motion vectors, and $i \notin \mathcal{S}^{k-1}$ denotes control points outside the instrument segmentation region. 

The tracking result represented by PADM can be acquired using the progressive finite Newton optimization~\cite{zhu2008fast} with step size:
	\begin{equation}
		\label{eq:deltasir}
		\Delta \mathbf{s}=-H_{ir}^{-1}(\mathbf{A_M}\mathbf{s}-\mathbf{b_M})-\lambda_{ir} H_{ir}^{-1}\frac{\partial\mathbf{s}_h}{\partial\mathbf{s}}{K}_{ir}\frac{\partial\mathbf{s}_h}{\partial\mathbf{s}}^{\top}\mathbf{s}    
	\end{equation}
	where the Hessian matrix $H_{ir}$ is computed by:
	\begin{equation}
		\label{eq:hir}
		H_{ir}=\mathbf{A_M}+\lambda_{ir}\frac{\partial\mathbf{s}_h}{\partial\mathbf{s}}{K}_{ir}\frac{\partial\mathbf{s}_h}{\partial\mathbf{s}}^{\top}
	\end{equation}
where the mask parameter matrices are reformatted as $\mathbf{A_M} =\frac{1}{\omega_{s}^2}\sum_{i=1}^{N_c}{M_{i,i}\begin{bmatrix}
			\mathbf{tt} ^{\top} & 0\\
			0 &\mathbf{tt} ^{\top}
	\end{bmatrix}}$,  $\mathbf{b_M} =\frac{1}{\omega_{s}^2}\sum_{i=1}^{N_c}{M_{i,i}\begin{bmatrix}
			x\mathbf{t} \\
			y\mathbf{t}
		\end{bmatrix}^{\top}}$.
${K}_{ir}$ is {the} homogeneous deformation matrix. 

Finally, update model $\mathbf{s}$. More details can be found in previous works\cite{LIU2023102775,lim2002estimation}.

\subsection{Tracking-Guided Inpainting}

Given the control-point correspondences between the current frame \(\mathcal{F}^k\) and the reference frame \(\mathcal{F}^0\), where \(\mathbf{p}_m^k\in\mathbb{R}^2\) and \(\mathbf{p}_m^0\in\mathbb{R}^2\) denote the image coordinates of the \(m\)-th control point in the current and reference frames, respectively, the rigid transformation \((\mathbf{R},\mathbf{T})\) is estimated by least squares:
\begin{equation}
(\hat{\mathbf{R}}, \hat{\mathbf{T}}) = \arg\min_{\mathbf{R}, \mathbf{T}} \sum_{m=1}^{N_c} \left\| p_m^0 - \mathbf{R} \, p_m^k - \mathbf{T} \right\|^2.
\label{eq:pose_estimation}
\end{equation}
The estimated rigid alignment is followed by non-rigid deformation
compensation using the piecewise affine deformation model (PADM)
described in Section~2.1.

The core completion uses Poisson fusion to ensure gradient continuity. For the occluded region $\Omega$, the depth field $f$ is obtained by solving:
\begin{equation}
\Delta f = \Delta g \;\; \text{in} \;\; \Omega, \quad f|_{\partial\Omega} = f^*|_{\partial\Omega},
\end{equation}
where $g$ is the guidance depth from the aligned reference. Prior to fusion, the Telea algorithm~\cite{telea2004image} provides fast initial inpainting. 
Finally, the original depth inside the instrument mask is replaced with the transformed reference depth via Poisson fusion. 
The same gradient-domain optimization is applied to RGB texture reconstruction using luminance-guided gradient transfer, forming a multi-modal inpainting pipeline.



\section{Results and Discussion}

\subsection{Datasets and Experiment Details}

We evaluate our framework on three publicly available surgical datasets. The synthetic TPS dataset~\cite{LIU2023102775} (SEQ-T1$\sim$SEQ-T7, $480\times640$/$480\times854$, 4,026 frames) provides ground-truth annotations for image inpainting. The EndoNeRF dataset~\cite{Wang2022Neural} (SEQ-E1, 63 frames, $640\times512$) and Hamlyn dataset~\cite{mountney2010three} (SEQ-H1$\sim$SEQ-H2, 150 frames, $288\times360$) are used for in vivo evaluation, with Hamlyn sequences processed following~\cite{Recasens2021EndoDepth}.

The framework is implemented in C++ with PyTorch and evaluated on a server equipped with an NVIDIA A10 GPU and an Intel 13700 CPU. MSDeSIS~\cite{psychogyios2022msdesis} serves as the MTN.

We compare against six methods: flow-guided methods FGT~\cite{zhang2024exploiting} and E2FGVI~\cite{Li2022E2FGVI}, 
NeRF-based EndoNeRF~\cite{Wang2022Neural} and Forplane~\cite{Yang2024Efficient}, and 3DGS-based EndoGS~\cite{Zhu2024EndoGS} and EndoGaussian~\cite{liu2025endogaussian}. NeRF- and 3DGS-based methods are evaluated for both image and depth inpainting, while the remaining methods are evaluated for image inpainting only.

\subsection{Performance on Inpainting}

We evaluate the proposed method on the TPS, EndoNeRF, and Hamlyn datasets. For TPS, ground-truth annotations are available; for EndoNeRF and Hamlyn, pseudo-labels generated by offline methods serve as benchmarks. Following~\cite{XIE2023Surgical}, all metrics are computed only on the inpainted regions.

\begin{figure}[!t]
    \centering

    \begingroup
    \captionsetup[subfloat]{labelformat=empty}

    \resizebox{\linewidth}{!}{%
    \subfloat[\label{fig:exp_img_inpainting_h1}]{%
        \begin{minipage}[t]{0.16\linewidth}
            \centering
            \includegraphics[width=\linewidth]{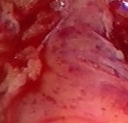}\\[0.5em]
            \includegraphics[width=\linewidth]{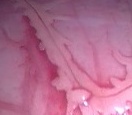}
            \par\vspace{-1mm}
            \raggedright
            \noindent\makebox[0pt][l]{%
                \rotatebox[origin=lt]{-25}{%
                    \scriptsize (a) Occlusion-free frame%
                }%
            }
        \end{minipage}
    }
    \subfloat[\label{fig:exp_img_inpainting_h2}]{%
        \begin{minipage}[t]{0.16\linewidth}
            \centering
            \includegraphics[width=\linewidth]{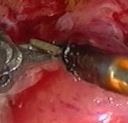}\\[0.5em]
            \includegraphics[width=\linewidth]{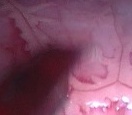}
            \par\vspace{-1mm}
            \raggedright
            \noindent\makebox[0pt][l]{%
                \rotatebox[origin=lt]{-25}{%
                    \scriptsize (b) Input image%
                }%
            }
        \end{minipage}
    }
    \subfloat[\label{fig:exp_img_inpainting_h3}]{%
        \begin{minipage}[t]{0.16\linewidth}
            \centering
            \includegraphics[width=\linewidth]{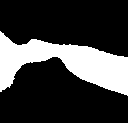}\\[0.5em]
            \includegraphics[width=\linewidth]{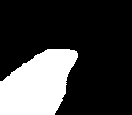}
            \par\vspace{-1mm}
            \raggedright
            \noindent\makebox[0pt][l]{%
                \rotatebox[origin=lt]{-25}{%
                    \scriptsize (c) Instrument mask%
                }%
            }
        \end{minipage}
    }
    \subfloat[\label{fig:exp_img_inpainting_h4}]{%
        \begin{minipage}[t]{0.16\linewidth}
            \centering
            \includegraphics[width=\linewidth]{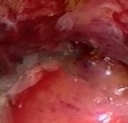}\\[0.5em]
            \includegraphics[width=\linewidth]{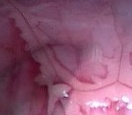}
            \par\vspace{-1mm}
            \raggedright
            \noindent\makebox[0pt][l]{%
                \rotatebox[origin=lt]{-25}{%
                    \scriptsize (d) FGT%
                }%
            }
        \end{minipage}
    }
    \subfloat[\label{fig:exp_img_inpainting_h_E2FGVI}]{%
        \begin{minipage}[t]{0.16\linewidth}
            \centering
            \includegraphics[width=\linewidth]{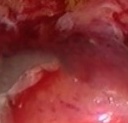}\\[0.5em]
            \includegraphics[width=\linewidth]{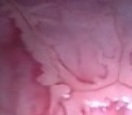}
            \par\vspace{-1mm}
            \raggedright
            \noindent\makebox[0pt][l]{%
                \rotatebox[origin=lt]{-25}{%
                    \scriptsize (e) E2FGVI%
                }%
            }
        \end{minipage}
    }
    \subfloat[\label{fig:exp_img_inpainting_h_diffuser}]{%
        \begin{minipage}[t]{0.16\linewidth}
            \centering
            \includegraphics[width=\linewidth]{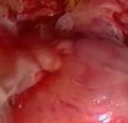}\\[0.5em]
            \includegraphics[width=\linewidth]{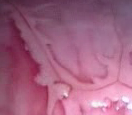}
            \par\vspace{-1mm}
            \raggedright
            \noindent\makebox[0pt][l]{%
                \rotatebox[origin=lt]{-25}{%
                    \scriptsize (f) DiffuEraser%
                }%
            }
        \end{minipage}
    }
    \subfloat[\label{fig:exp_img_inpainting_h_ours}]{%
        \begin{minipage}[t]{0.16\linewidth}
            \centering
            \includegraphics[width=\linewidth]{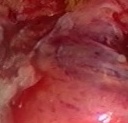}\\[0.5em]
            \includegraphics[width=\linewidth]{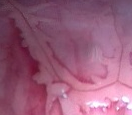}
            \par\vspace{-1mm}
            \raggedright
            \noindent\makebox[0pt][l]{%
                \rotatebox[origin=lt]{-25}{%
                    \scriptsize (g) Ours%
                }%
            }
        \end{minipage}
    }
    }%
    \endgroup

    \par\vspace{-6mm}

    \resizebox{\linewidth}{!}{%
    \subfloat[\label{fig:exp_img_inpainting_transparency1}W/O inpainting]{%
        \includegraphics[width=0.25\linewidth]{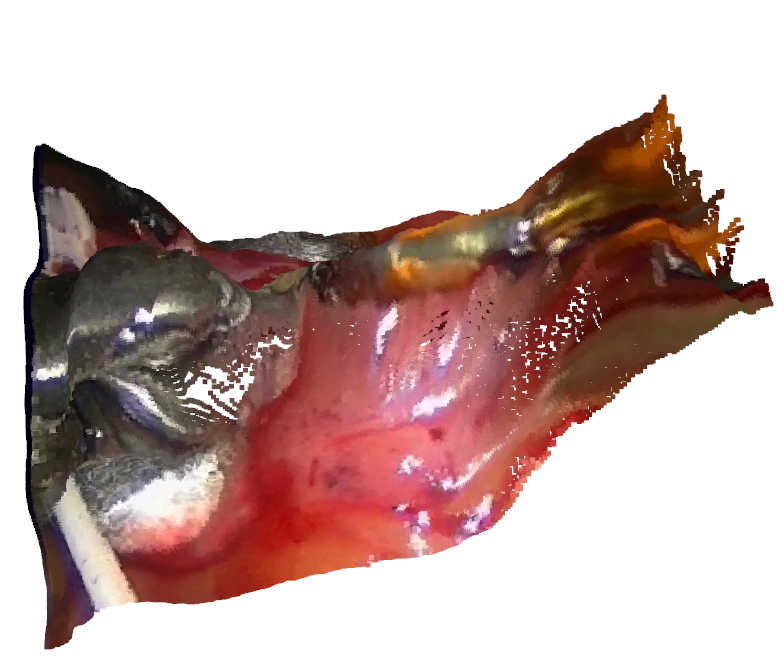}
    }
    \subfloat[\label{fig:exp_img_inpainting_transparency2}W inpainting]{%
        \includegraphics[width=0.25\linewidth]{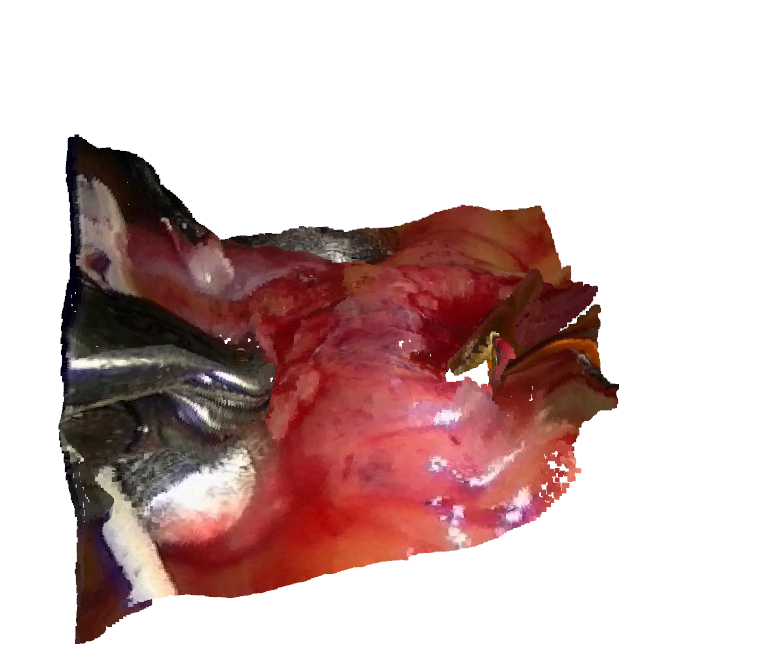}
    }
    \subfloat[\label{fig:exp_img_inpainting_transparency3}W/O inpainting]{%
        \includegraphics[width=0.25\linewidth]{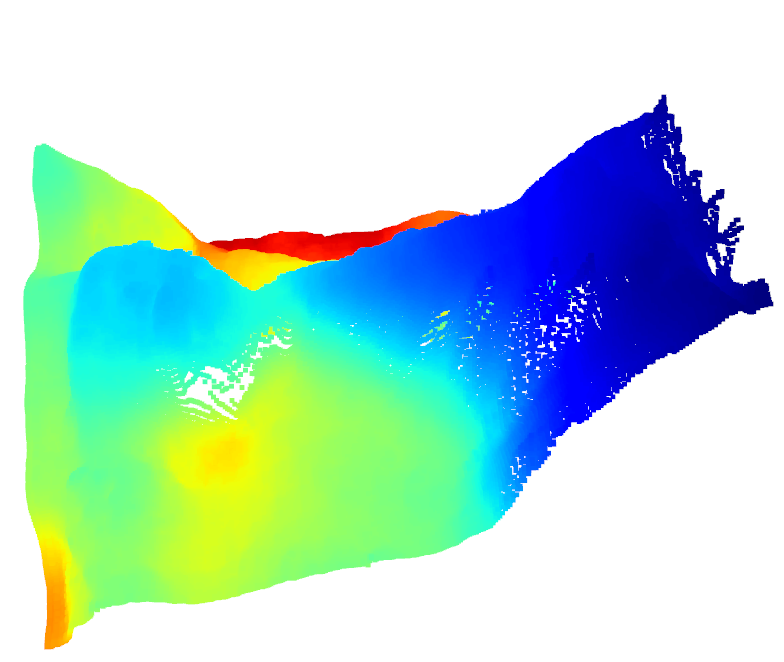}
    }
    \subfloat[\label{fig:exp_img_inpainting_transparency4}W inpainting]{%
        \includegraphics[width=0.25\linewidth]{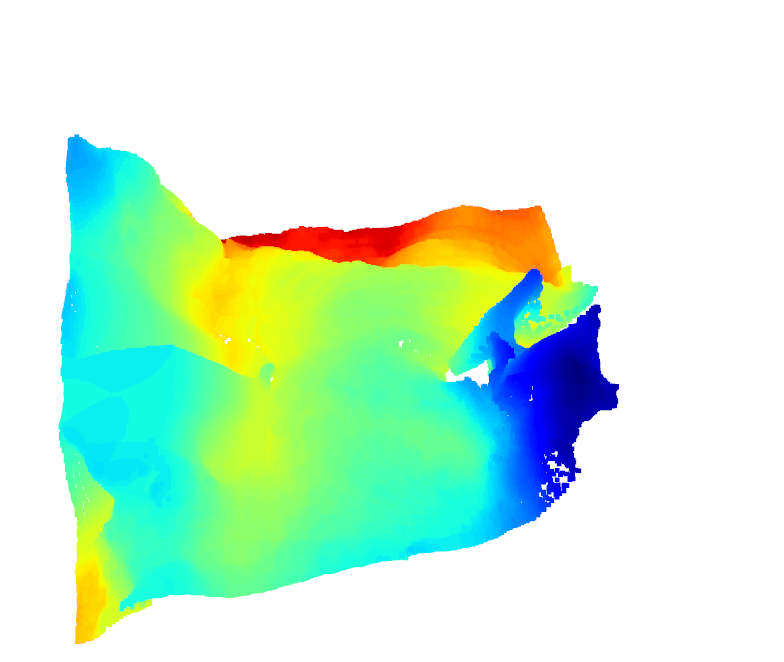}
    }
    }%

    \caption{Visualization of image inpainting results on the Hamlyn dataset. \textbf{Top row:} Comparison of inpainting methods on endoscopic sequences. Rows display different sequences: SEQ-H1 (top) and SEQ-H2 (bottom). \textbf{Bottom row:} 3D visualizations of the reconstructed surgical scene with (W) and without (W/O) inpainting for sequence SEQ-H1.}
    \label{fig:exp_img_inpainting_h_combined}
\end{figure}

\begin{figure}[H]
    \centering
    \includegraphics[width=0.9\linewidth]
    {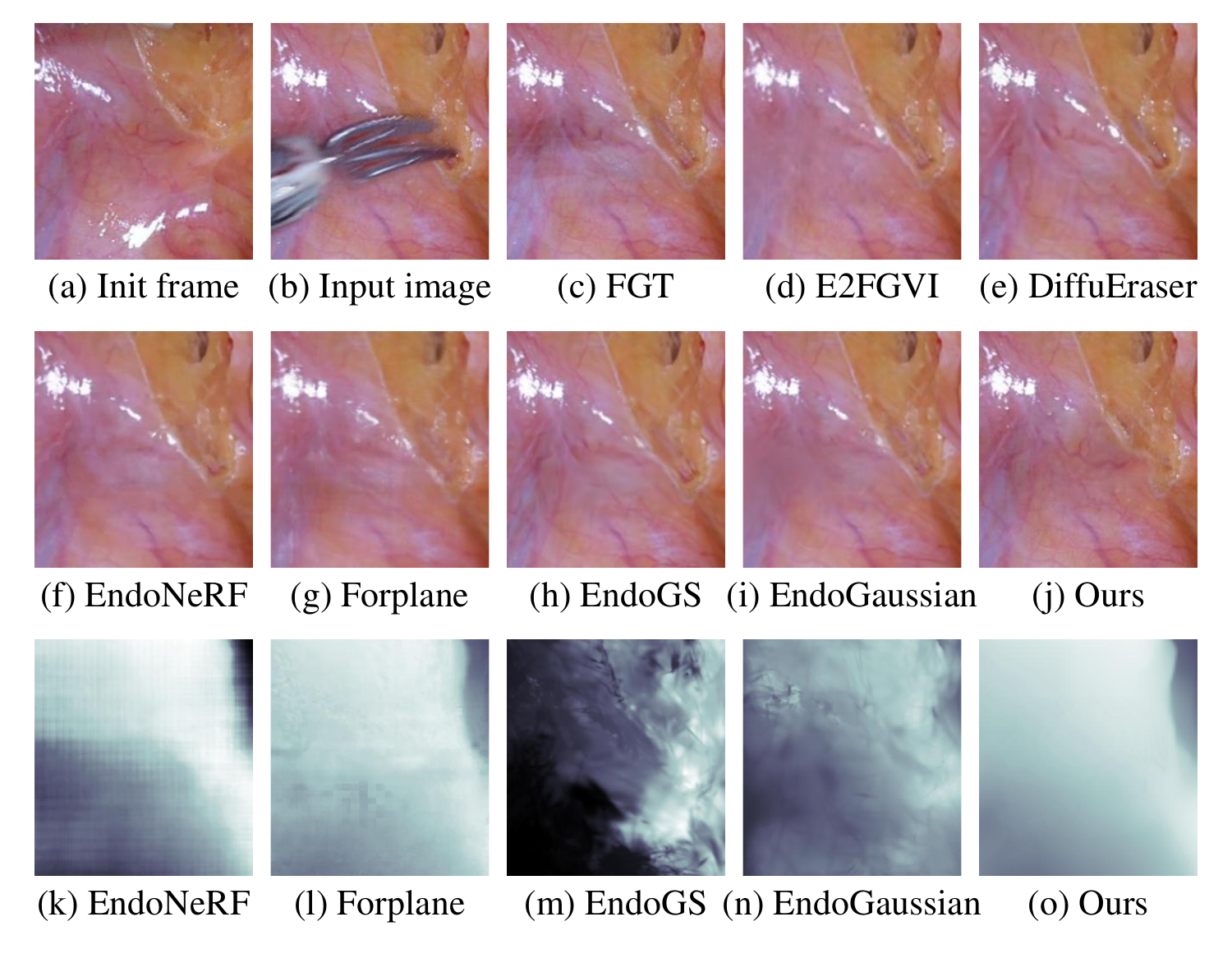}
    \caption{Visualization of comparative results on the EndoNeRF dataset.
    The first two rows present image inpainting results, while the bottom
    row displays depth inpainting results.}
    \label{fig:exp_img_inpainting_e}
\end{figure}

\textbf{Image inpainting.} On EndoNeRF and Hamlyn (Table~\ref{tab:exp_image_inpainting}), our method achieves PSNR/SSIM values of 23.10 dB/0.9888 on SEQ-E1 and 22.49 dB/0.9735 on SEQ-H1. Fig.~\ref{fig:exp_img_inpainting_h_combined} and Fig.~\ref{fig:exp_img_inpainting_e} show that our method removes instrument artifacts and reconstructs clearer anatomical details than flow-guided and NeRF/3DGS-based methods, yielding a more informative field of view.

\textbf{Depth inpainting.}  On SEQ-E1 (Table \ref{tab:exp_depth_inpainting}), our method achieves an MAE of 0.0481 and a $\delta_1$ of 0.9646. Forplane achieves an MAE of 0.0323 and a $\delta_1$ of 0.9781, while EndoGaussian and EndoGS achieve MAEs of 0.0852 and 0.0830, with corresponding $\delta_1$ values of 0.8920 and 0.8823, respectively. Although Forplane achieves better depth metrics, our framework jointly performs image and depth inpainting without per-scene retraining, supporting efficient frame-by-frame scene recovery.

\begin{table}[t]
\centering
\caption{Quantitative evaluation of image inpainting using pseudo-labels on the EndoNeRF and Hamlyn datasets.}
\label{tab:exp_image_inpainting}

\begingroup
\fontsize{9}{10.5}\selectfont
\setlength{\tabcolsep}{2pt}
\renewcommand{\arraystretch}{1.12}

\begin{tabular}{lcccccc}
\hline
\multirow{2}{*}{Methods}
& \multicolumn{2}{c}{SEQ-E1}
& \multicolumn{2}{c}{SEQ-H1}
& \multicolumn{2}{c}{SEQ-H2} \\
\cline{2-3} \cline{4-5} \cline{6-7}
& PSNR$\uparrow$ & SSIM$\uparrow$
& PSNR$\uparrow$ & SSIM$\uparrow$
& PSNR$\uparrow$ & SSIM$\uparrow$ \\
\hline
FGT
& 22.39 & 0.9878
& 22.47 & 0.9738
& 20.78 & 0.9917 \\

E2FGVI
& 26.10 & 0.9897
& 23.65 & 0.9787
& 25.25 & 0.9957 \\

EndoNeRF
& 25.97 & 0.9886
& 22.10 & 0.9724
& 19.55 & 0.9916 \\

Forplane
& 24.80 & 0.9873
& 20.68 & 0.9617
& 20.13 & 0.9904 \\

EndoGaussian
& 26.43 & 0.9903
& 22.47 & 0.9683
& 19.84 & 0.9887 \\

EndoGS
& 23.26 & 0.9876
& 22.57 & 0.9746
& 18.22 & 0.9867 \\

Ours
& 23.10 & 0.9888
& 22.49 & 0.9735
& 22.07 & 0.9930 \\
\hline
\end{tabular}
\endgroup
\end{table}

\begin{table}[H]
\centering
\caption{Quantitative evaluation of depth inpainting using pseudo-labels on the EndoNeRF and Hamlyn datasets.}
\label{tab:exp_depth_inpainting}

\begingroup
\fontsize{9}{10.5}\selectfont
\setlength{\tabcolsep}{3pt}
\renewcommand{\arraystretch}{1.12}

\begin{tabular}{lcccccc}
\hline
\multirow{2}{*}{Methods}
& \multicolumn{2}{c}{SEQ-E1}
& \multicolumn{2}{c}{SEQ-H1}
& \multicolumn{2}{c}{SEQ-H2} \\
\cline{2-3} \cline{4-5} \cline{6-7}
& MAE$\downarrow$ & $\delta_1\uparrow$
& MAE$\downarrow$ & $\delta_1\uparrow$
& MAE$\downarrow$ & $\delta_1\uparrow$ \\
\hline
Forplane
& 0.0323 & 0.9781
& 0.0434 & 0.8822
& 0.0452 & 0.8998 \\

EndoGaussian
& 0.0852 & 0.8920
& 0.0875 & 0.7481
& 0.0536 & 0.8642 \\

EndoGS
& 0.0830 & 0.8823
& 0.0729 & 0.7846
& 0.0454 & 0.8979 \\

Ours
& 0.0481 & 0.9646
& 0.0583 & 0.8367
& 0.0508 & 0.8673 \\
\hline
\end{tabular}
\endgroup
\end{table}

\subsection{Computation Time Analysis}

SPMA reduces tracking time by $14.7\%$ compared with pMRF-ADS (Table~\ref{tb1}) by reusing the previous frame's segmentation. MTN inference takes 11.6, 13.4, 13.9, and 14.2~ms at resolutions of $288\times360$, $480\times640$, $512\times640$, and $480\times854$, respectively. The tracking-guided inpainting pipeline takes 29.0~ms per frame, including 0.45~ms for geometric alignment.


Based on the dual-branch framework illustrated in Fig.~\ref{fig:overall}, the latency at $480\times640$ resolution is $\max(35.2,13.4)+29.0=64.2$~ms, corresponding to 15.58~fps, which shows its potential for online processing. 

\begin{table}[htpb]
\centering
\small
\centering
\caption{Processing time (in milliseconds) comparison of pMRF-ADS and SPMA methods on SEQ-E1. Mesh size of PADM is $7\times7$. MRF (Eq.~\ref{eq:mrf_energy_minimization}) and regression denote the two stages of the methods.}
\label{tab:time_spma}
\setlength{\tabcolsep}{3pt}
\begin{tabular}{lcc}
\hline
 & pMRF-ADS & SPMA \\ \hline
MRF & 23.85 & 18.32 \\
Regression & 17.43 & 16.91 \\
Total & 41.28 & 35.23 \\ \hline
\end{tabular}
\label{tb1}
\end{table}

\subsection{Comparison of SPMA with pMRF-ADS}

Table~\ref{tb2} compares SPMA with the baseline pMRF-ADS for image inpainting on the TPS dataset using PSNR, SSIM, and LPIPS. SPMA improves tracking efficiency by $14.7\%$ (Table~\ref{tab:time_spma}) while maintaining comparable or better inpainting quality. For example, on SEQ-T1, PSNR increases from 17.42 to 17.52~dB, while on SEQ-T6, SSIM increases from 0.9964 to 0.9969. LPIPS is also comparable or lower, decreasing from 0.0040 to 0.0037 on SEQ-T5. These results demonstrate that SPMA improves computational efficiency without compromising inpainting quality.

\begin{table}[htpb]
\centering
\small
\centering
\caption{Accuracy of image inpainting on the TPS dataset. $\uparrow$ and $\downarrow$ indicate the direction of preference for each metric.}
\label{tab:spma_comparison}
\setlength{\tabcolsep}{2pt}
\begin{tabular}{c ccc@{\hspace{5pt}}ccc}
\hline
\multirow{2}{*}{Seq.}
& \multicolumn{3}{c}{pMRF-ADS+TGI}
& \multicolumn{3}{c}{SPMA+TGI} \\
& PSNR$\uparrow$ & SSIM$\uparrow$ & LPIPS$\downarrow$
& PSNR$\uparrow$ & SSIM$\uparrow$ & LPIPS$\downarrow$ \\ \hline
T1 & 17.42 & 0.9975 & 0.0187 & 17.52 & 0.9975 & 0.0183 \\
T2 & 18.07 & 0.9977 & 0.0168 & 18.31 & 0.9978 & 0.0161 \\
T3 & 20.31 & 0.9970 & 0.0090 & 20.67 & 0.9971 & 0.0089 \\
T4 & 19.30 & 0.9967 & 0.0120 & 19.34 & 0.9970 & 0.0122 \\
T5 & 19.39 & 0.9973 & 0.0040 & 19.74 & 0.9974 & 0.0037 \\
T6 & 19.11 & 0.9964 & 0.0095 & 19.38 & 0.9969 & 0.0091 \\
T7 & 17.90 & 0.9932 & 0.0291 & 18.03 & 0.9936 & 0.0283 \\ \hline
\end{tabular}
\label{tb2}
\end{table}

\FloatBarrier

\section{Conclusion}
This paper introduced a tracking-guided framework for online 3D surgical scene reconstruction. By integrating geometric rectification, multi-task depth estimation and instrument segmentation, and segmentation-prior embedded motion tracking, the method avoids bidirectional optical flow and per-scene retraining. Experiments on synthetic and real endoscopic datasets demonstrate competitive image and depth inpainting quality at near-real-time speeds. Future work will focus on improving computational efficiency for real-time processing of high-resolution endoscopic video.




\FloatBarrier
\section{Compliance with Ethical Standards}

This article does not contain any studies with human participants or animals performed by any of the authors. The authors declare that they have no competing interests.

\section{Acknowledgments}

This work was supported by National Key R$\&$D Program of China (Grant No.2023YFB4705700), National Natural Science Foundation of China (92048202), Zhejiang Province Key Research and Development Program: development of core components and system of surgical robot (NO. 2023C03010), Self-Planned Task (NO. SKLRS202010B,  SKLRS202209B), China Postdoctoral Science Foundation (2025M784391). 
ChatGPT was used to assist with language polishing. It was not used to generate core research code, experimental data, or scientific results. 

\bibliographystyle{IEEEbib}
\bibliography{references}

\end{document}